\documentclass[conference]{IEEEtran}
\IEEEoverridecommandlockouts
\usepackage[utf8]{inputenc}
\usepackage[T1]{fontenc}
\usepackage{cite}
\usepackage{amsmath,amssymb,amsfonts}
\usepackage{graphicx}
\usepackage{textcomp}
\usepackage{xcolor}
\usepackage{booktabs}
\usepackage{multirow}
\usepackage[hidelinks]{hyperref}

\newif\ifanonimo
\anonimofalse

\begin{document}

\title{What Does Layer Pruning Remove? Answer Format and Knowledge in Depth-Pruned Language Models}

\ifanonimo
\author{\IEEEauthorblockN{Anonymous Authors}}
\else
\author{
\IEEEauthorblockN{Guilherme Dallmann Lima}
\IEEEauthorblockA{\textit{Federal University of Pelotas}\\
Pelotas, Brazil\\
gdlima@inf.ufpel.edu.br}
\and
\IEEEauthorblockN{Ulisses Brisolara Corrêa}
\IEEEauthorblockA{\textit{Federal University of Pelotas}\\
Pelotas, Brazil\\
ulisses@inf.ufpel.edu.br}
\and
\IEEEauthorblockN{Marilia Rosa Silveira}
\IEEEauthorblockA{\textit{Federal University of Pelotas}\\
Pelotas, Brazil\\
mrsilveira@inf.ufpel.edu.br}
\and
\IEEEauthorblockN{Larissa Astrogildo de Freitas}
\IEEEauthorblockA{\textit{Federal University of Pelotas}\\
Pelotas, Brazil\\
larissa@inf.ufpel.edu.br}
}
\fi

\maketitle

\begin{abstract}
Layer pruning is one of the simplest ways to reduce the inference cost of Large Language Models, but it is usually evaluated with multiple-choice MMLU, in which the model must output the letter of the correct option. We investigate whether the accuracy drop after pruning reflects a loss of information about the answer or a loss of the ability to answer in the letter format. We removed eight-layer blocks from three base models (Qwen3-8B, Mistral-7B, and OLMo-2-7B) and evaluated the same questions in the letter and cloze formats, with controlled prompt variants, linear probes, attention-head ablation, and a short format fine-tuning. The outcome depends on block depth. Removing blocks from the first half of the network drives both the letter format and the probe close to chance. Removing blocks centered between 53\% and 76\% of the depth drives the letter format to chance, while a linear probe still recovers the correct answer from the representations of the options at the original level, and fine-tuning on 2,000 non-MMLU questions restores 81\% to 88\% of the original letter accuracy. Ablating 32 final-layer heads, selected on disjoint questions, reduces letter accuracy by up to 34 percentage points without changing cloze accuracy, and probe accuracy predicts which models recover the format ($\rho=0.80$). The letter format thus overestimates the information lost when these blocks are removed.
\end{abstract}

\begin{IEEEkeywords}
Large Language Models, Layer Pruning, Model Compression, Evaluation, Interpretability
\end{IEEEkeywords}

\section{Introduction}
As Large Language Models (LLMs) grow, the computational cost of running them has become an obstacle to their use in resource-constrained settings. Among compression techniques, layer pruning stands out for its simplicity, since it removes entire transformer layers and reduces inference time without specialized hardware~\cite{men2025shortgpt,gromov2025unreasonable}.

Several criteria have been proposed to choose which layers to remove, such as the angular distance between the input and output of a block~\cite{gromov2025unreasonable}, Block Influence~\cite{men2025shortgpt}, and combinations of similarity and update magnitude~\cite{simdiff2026}. Most of these works evaluate pruned models on MMLU~\cite{hendrycks2021mmlu} in the multiple-choice format, in which the model reads the options labeled A to D and must assign the highest probability to the correct letter.

However, answering in the letter format requires more than identifying the answer: the model must also bind the chosen content to an arbitrary symbol, an ability that Robinson et al. term multiple-choice symbol binding~\cite{robinson2023leveraging}, driven by a sparse set of attention heads~\cite{wiegreffe2025answer}. Pruning may therefore appear to erase the model's knowledge even if information about the answer is still present in its representations. The cloze format, which scores the likelihood of each option's text, does not require symbol binding, but its ranking is sensitive to the prior likelihood and length of the answer strings and therefore relies on normalization~\cite{gu2025olmes}, so neither format is a direct measure of knowledge.

The main goal of this study is to investigate whether the abrupt drop in multiple-choice accuracy after pruning~\cite{gromov2025unreasonable,shi2026collapse} reflects a loss of information about the answer or a loss of answer format. Our contributions are: (i) a depth sweep on three base models that, by combining both formats with linear probes, distinguishes the blocks whose removal eliminates information about the answer from the blocks whose removal only affects the letter format; (ii) evidence that, for the latter, the information remains linearly accessible but does not reach the answer position, and that, in the full model, this format depends on a few heads in the final layers; and (iii) a demonstration that a short fine-tuning without MMLU data recovers the letter format precisely in the models where the probe finds the information. As an exploratory result, we also show that the ranking of pruning criteria can change with the format.

\begin{figure*}[t]
\centering
\includegraphics[width=0.7\textwidth]{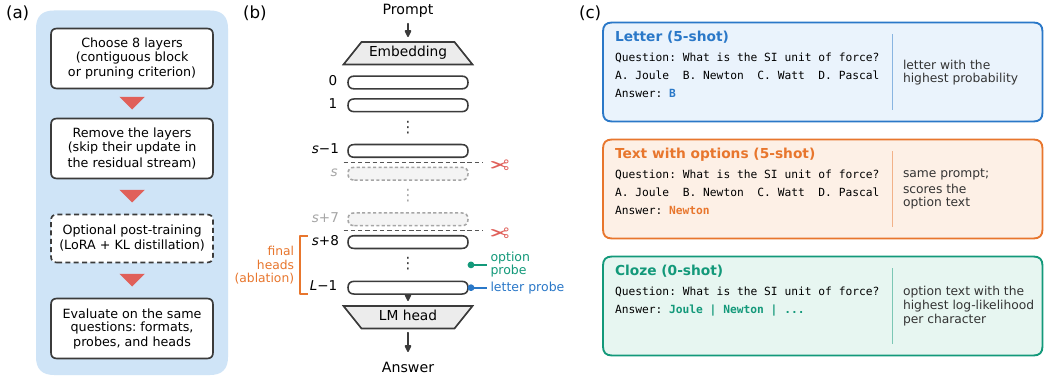}
\caption{Overview of the study. (a) Procedure: eight layers are removed (contiguous block or pruning criterion), with optional post-training. (b) The update of layers $s$ to $s+7$ is skipped; the option probe reads the mean over each option's tokens and the letter probe the last prompt position, at five fixed depths; final heads are ablated in the full model. (c) Evaluation formats (demonstrations omitted).}
\label{fig:overview}
\end{figure*}

\section{Background and Related Work}\label{sec:related}
\subsection{Layer Pruning and Evaluation Formats}
In a transformer, each layer reads the residual stream, computes an update through attention and the MLP, and adds it back to the stream. Removing a layer therefore means skipping its update, so the next layer directly receives the output of the previous one. The main pruning criteria used in this study are:

\textbf{Angular distance:} measures the angle between the residual stream before and after a block of contiguous layers, and the block with the smallest distance is removed~\cite{gromov2025unreasonable}.

\textbf{Block Influence (BI):} measures one minus the cosine similarity between the input and output of each layer, and the layers with the lowest influence are removed~\cite{men2025shortgpt}.

\textbf{Relative norm and SimDiff:} the relative norm measures the size of the update relative to the residual stream, $\lVert\Delta_\ell\rVert/\lVert h_\ell\rVert$, while SimDiff combines similarity with the magnitude of this difference~\cite{simdiff2026}.

The same multiple-choice question can also be presented in different formats that require different abilities from the model~\cite{gu2025olmes}. In the \textbf{letter format}, the options appear in the context, labeled A to D, and the answer is the letter with the highest probability, which requires binding the content to the symbol~\cite{robinson2023leveraging}. In the \textbf{cloze format}, the options do not appear in the context, and the answer is the option whose text receives the highest likelihood after the question.

\subsection{Related Work}
Gromov et al.~\cite{gromov2025unreasonable} removed contiguous blocks of layers selected by the smallest angular distance and observed that MMLU remains stable up to a certain fraction of removed layers and then drops abruptly to chance, which the authors interpret as a sign that pretraining may not fully use the deeper layers. ShortGPT~\cite{men2025shortgpt} proposed Block Influence to remove the layers that least change the residual stream, preserving multiple-choice benchmarks while generative tasks degrade sharply.

Shi et al.~\cite{shi2026collapse} analyzed this collapse with the logit lens and attributed it to the removal of early-to-middle layers, which prevents the decision transition from occurring, rather than to a loss of hidden representations. This is the closest work to ours; however, the authors do not separate the letter format from the cloze format, do not use probes to locate the depths at which answer information remains decodable, and, although they fine-tune pruned models, do not test whether the answer format specifically can be recovered. Song et al.~\cite{song2026demystifying} observed that the importance of each Qwen3-8B layer changes with the evaluation protocol, but removed individual layers. Siddiqui et al.~\cite{siddiqui2024deeper} observed that adaptive (Shapley-based) layer importance metrics trade off performance across tasks, and Lu et al.~\cite{lu2024reassessing} showed that removing the last layers and fine-tuning only the last remaining layers and the LM head is competitive with more sophisticated criteria.

Other works argued that, after quantization and unstructured pruning, knowledge may be displaced rather than forgotten~\cite{hoang2023compressed}, showed that models with high unstructured sparsity may pick the correct option yet fail to generate the answer~\cite{wen2026benchmark}, and found that recovery after pruning depends on the healing data and on which parameters are trained~\cite{salim2026fragility,dhoka2026breaks}. Regarding the mechanism of the letter format, Wiegreffe et al.~\cite{wiegreffe2025answer} traced answer-symbol prediction to a sparse set of attention heads in the second half of the network (layers 22--29 of 32 in OLMo-7B), similar to the correct-letter heads of Chinchilla~\cite{lieberum2023circuit}, and Tulchinskii et al.~\cite{tulchinskii2024wise} found heads that select the correct option even when the output is wrong. Finally, linear probes show that models can represent the correct answer even when their output is wrong~\cite{park2025kappa,gekhman2025inside}, as long as probe accuracy is interpreted against control baselines~\cite{hewitt2019designing}.

These works do not verify whether information about the answer is still represented in the pruned model, nor whether the lost format can be recovered without benchmark data. We therefore combine, on the same questions, controlled evaluation formats, head ablation, linear probes, and a short format fine-tuning.

\section{Methodology}\label{sec:method}
Fig.~\ref{fig:overview} summarizes our procedure. \textbf{Models and pruning:} we used three base models: Qwen3-8B-Base, with 36 layers~\cite{qwen3}; Mistral-7B-v0.1, with 32 layers~\cite{jiang2023mistral}; and OLMo-2-1124-7B, with 32 layers~\cite{olmo2}. Removing a layer means skipping its update to the residual stream. We removed blocks of eight contiguous layers starting at every odd index, and each block is identified by its starting layer and its relative center in depth. In addition, nine criteria selected eight layers each: angular distance~\cite{gromov2025unreasonable}; BI~\cite{men2025shortgpt}; relative norm; SimDiff~\cite{simdiff2026}; an oracle that removes the layers with the smallest individual loss increase ($\Delta$NLL); CKA redundancy~\cite{kornblith2019similarity} between layer updates, computed after excluding tokens with massive activations~\cite{sun2024massive}; two rules that combine norm and redundancy, with one-shot and greedy selection; and the combination $z(\text{norm})-z(R)$. Five random subsets of eight layers were used as controls.

\textbf{Evaluation formats:} questions were sampled from the MMLU test set with a fixed seed, and the demonstrations of each prompt come from the development set of the same subject. In the letter format, we used a 5-shot prompt, and the answer is the letter, from A to D, with the highest probability. In the cloze format, we used a 0-shot prompt of the form ``Question: \ldots\ Answer:'', and the answer is the option with the highest log-likelihood normalized by the number of characters. Since these two conditions also differ in the number of demonstrations and in prompt structure, we evaluated three control formats: the 0-shot letter format; the 5-shot cloze format; and the \textbf{text-with-options format}, which uses exactly the 5-shot prompt of the letter format, with the labeled options in the context, but whose demonstrations answer with the option text and whose answer is the option with the highest normalized log-likelihood. This last format thus differs from the letter format in the output symbol, both in the evaluated answer and in the answers of the demonstrations. 95\% confidence intervals were obtained by paired bootstrap over questions. Table~\ref{tab:config} summarizes the questions and blocks used in each experiment, which explains the small differences in original-model accuracy across sections.

\begin{table}[t]
\caption{Questions and blocks used in each experiment. The original model's letter accuracy is 76.8\%, 62.5\%, and 62.0\% (Qwen3-8B, Mistral-7B, and OLMo-2-7B) on 2,000 questions, 77.0\%, 62.1\%, and 62.2\% on 4,000, and 79.0\%, 66.0\%, and 64.4\% on the first 500.}
\label{tab:config}
\centering
\setlength{\tabcolsep}{3pt}
\footnotesize
\begin{tabular}{p{2.4cm}p{1.9cm}p{3.6cm}}
\toprule
Experiment & Questions & Blocks (starting layer) \\
\midrule
Formats and probes & 2,000 & all; criteria \\
Control formats & first 1,000 & all \\
Post-training (Tab.~\ref{tab:pos}) & 4,000 & 3, 11, 19, 27 (Qwen); 3, 9, 15, 21 \\
Layer restoration & first 500 & 11 (Qwen); 9 (others) \\
Head ablation & selection: 500--999; evaluation: 0--499 & full model \\
Format fine-tuning & training: 2,000 external; evaluation: 2,000 & 11, 19 (Qwen); 9, 15; norm \\
\bottomrule
\end{tabular}
\end{table}

\textbf{Post-training:} after pruning, we trained rank-16 LoRA adapters~\cite{hu2022lora} ($\alpha=32$) on the attention and MLP projections of the remaining layers, with KL distillation from the unpruned model, using 10 million FineWeb-Edu tokens~\cite{penedo2024fineweb} in sequences of 2,048 tokens, a learning rate of $2\times10^{-4}$ with cosine decay, and AdamW. For Qwen3-8B, we ran two seeds, which differed by less than one percentage point on all metrics.

\textbf{Layer and head ablation:} we removed the block centered at about 40\% of the depth and reinserted each layer of the block individually. In the full model, we computed the direct logit attribution of each attention head, at the last prompt position, toward the difference between the logit of the correct letter and the mean of the other letters. Heads were ranked by this attribution on a selection set and zeroed jointly ($k\in\{8,16,32\}$) on a disjoint evaluation set, compared with $k$ random heads from the same layers, with three seeds.

\textbf{Linear probes:} we trained two probes at five depths ($0$, $L/4$, $L/2$, $3L/4$, and $L$). For the \textbf{option probe}, each option is processed separately as a continuation of the cloze prompt, that is, after the question and without the other options in the context, as in the evaluation of that format. The residual stream of each option token is RMS-normalized, and the mean over these tokens forms the option representation, which is therefore conditioned on the question. The probe scores the four options with a single weight vector. The \textbf{letter probe} takes the residual stream at the last position of the letter-format prompt and classifies among the four letters. Both are L2-regularized logistic regressions, evaluated by five-fold cross-validation grouped by subject, so that no subject appears in both training and test of the same fold, with regularization chosen on an inner fold. As controls, in the spirit of the control tasks of Hewitt and Liang~\cite{hewitt2019designing}, we used probes with shuffled labels and probes on the non-contextual embedding layer. The probe measures whether information about the correct answer is linearly accessible, not whether the model uses it.

\textbf{Format recovery:} we trained a new rank-16 LoRA adapter, with the loss only on the letter token, for 250 steps (learning rate $10^{-4}$, eight examples per step), on 2,000 questions from the MMLU auxiliary training set (ARC, OBQA, RACE, and others), which contains no test questions, presented in the letter format with zero to two demonstrations. Questions whose prompt exceeded 768 tokens were discarded (512 for the unpruned Qwen3-8B control, due to memory limits, leaving 1,397). The fine-tuning was applied to post-trained pruned models and, as a control, to the unpruned model.

\section{Results and Discussion}\label{sec:results}
\subsection{Format and Information Across Depth}
\begin{figure*}[t]
\centering
\includegraphics[width=0.8\textwidth]{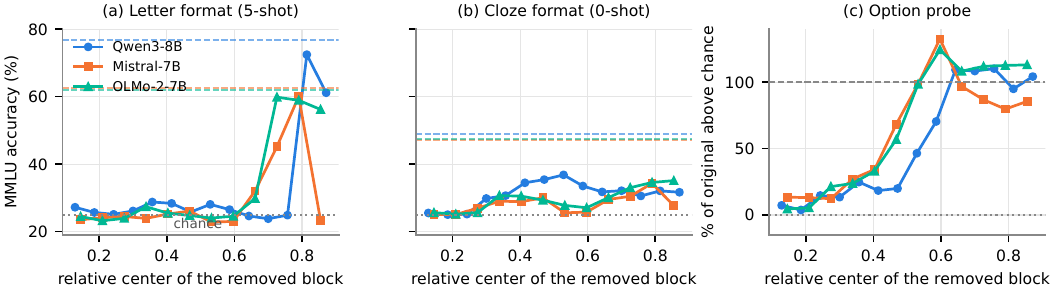}
\caption{(a)--(b) MMLU accuracy after removing an eight-layer block, by the block's relative center (no post-training); dashed: original; dotted: chance. (c) Option-probe accuracy after the block, as a percentage of the original above chance.}
\label{fig:prof}
\end{figure*}

Fig.~\ref{fig:prof} shows letter and cloze accuracy after removing each block, together with the option-probe accuracy measured at the first depth after the block (and not before $L/2$), as a fraction of the original model's above-chance accuracy at the same depth. Four regions can be observed.

In the first, removing blocks centered up to about 40\% of the depth (47\% in Qwen3-8B) drives the letter format to chance, and the probe retains only 4\% to 34\% of the original above-chance accuracy. The cloze format also falls to chance for the earliest blocks and stays partially above it for the following ones, reaching 35.4\% in Qwen3-8B and about 30\% in the other models. In this region, therefore, there is a real, if partial, loss of information about the answer. In the second, transition region, which contains the blocks centered at 47\% (Mistral-7B and OLMo-2-7B) and between 53\% and 59\% (Qwen3-8B), the probe recovers 47\% to 70\% of the original, and the letter format remains at chance.

The third region comprises the blocks centered between 53\% and 76\% of the depth (starting at layers 19 to 23 in Qwen3-8B and 13 to 17 in the other models). There, the letter format stays between 22.8\% and 32.0\%, that is, close to chance, while the probe recovers 97\% to 133\% of the original above-chance accuracy (above 100\% because pruning shifts the probe's peak deeper). For these blocks, the information about the answer remains linearly accessible, but the model does not express it in the letter format. Finally, in the fourth region, removing the final blocks preserves the letter format (72.5\% vs.\ 76.8\% in Qwen3-8B; 60.1\% vs.\ 62.5\% in Mistral-7B; 59.9\% vs.\ 62.0\% in OLMo-2-7B) and the probe (80\% to 113\% of the original), while the cloze format drops to 32\%--34\%. The only exception is the last block of Mistral-7B, whose removal drives the letter format back to chance.

The control formats (first 1,000 questions) show that this dissociation is due neither to the number of demonstrations nor to the prompt. With the same number of demonstrations, in the 21 blocks centered between 25\% and 65\% of the depth, cloze exceeded letter by 4.2 percentage points on average with zero demonstrations and by 4.3 with five (confidence interval excluding zero in 12 and 10 blocks), and never favored the letter. In the original models, text with options is close to the letter format (73.6\%, 60.6\%, and 59.8\% versus 76.0\%, 62.8\%, and 61.6\%). In the third region it also stays near chance (1.5 to 8.0 points above letter; interval excluding zero in two Qwen3-8B blocks), so without fine-tuning neither output symbol expresses the information captured by the probe. In the fourth region, with an identical prompt, the letter format keeps 52\% to 95\% of the original above-chance accuracy and text with options only 21\% to 66\% (differences of 9 to 34 points, with the interval excluding zero in all seven blocks, the last Mistral-7B block excluded). Changing the output symbol, and with it the answers of the demonstrations, is therefore enough to change the conclusion about the removed block.

\subsection{Effect of Post-Training}
Distillation post-training brought all configurations close together in the cloze format (37.5\% to 41.7\%, 33.8\% to 36.9\%, and 35.3\% to 38.1\% in Qwen3-8B, Mistral-7B, and OLMo-2-7B), while letter accuracy varied widely (33.7\% to 72.1\%, 22.5\% to 59.1\%, and 25.7\% to 61.1\%). Table~\ref{tab:pos} shows that only removing the last block kept letter accuracy close to the original in all three models. A pre-registered hypothesis that the block at about 40\% of the depth would be the worst after post-training held only for Mistral-7B.

\begin{table}[t]
\caption{MMLU letter accuracy (\%) after removing a block of eight layers starting at layer $s$ and distillation post-training (4,000 questions).}
\label{tab:pos}
\centering
\setlength{\tabcolsep}{3pt}
\footnotesize
\begin{tabular}{lccccc}
\toprule
Model & Orig. & \multicolumn{4}{c}{Starting layer of the block ($s$)} \\
\midrule
Qwen3-8B & 77.0 & 45.0 (3) & 36.9 (11) & 33.1 (19) & 72.5 (27) \\
Mistral-7B & 62.1 & 28.9 (3) & 23.9 (9) & 26.8 (15) & 59.6 (21) \\
OLMo-2-7B & 62.2 & 29.4 (3) & 26.9 (9) & 26.4 (15) & 60.2 (21) \\
\bottomrule
\end{tabular}
\end{table}

\subsection{Layers and Heads Behind the Letter Format}
Removing the block centered at 40\% of the depth (layers 11 to 18 in Qwen3-8B and 9 to 16 in the other models) reduced letter accuracy to 27.8\%, 24.8\%, and 25.8\% in Qwen3-8B, Mistral-7B, and OLMo-2-7B, respectively, and reinserting any single layer did not recover it (20.0\% to 33.2\%). Conversely, removing each of these layers alone from the full model caused small losses, with letter accuracy between 72.4\% and 75.8\% in Qwen3-8B (vs.\ 79.0\%), 55.0\% and 62.0\% in Mistral-7B (vs.\ 66.0\%), and 58.6\% and 62.6\% in OLMo-2-7B (vs.\ 64.4\%). Thus, the letter format does not depend on a specific layer, but on the set of removed layers.

\begin{figure*}[t]
\centering
\includegraphics[width=0.8\textwidth]{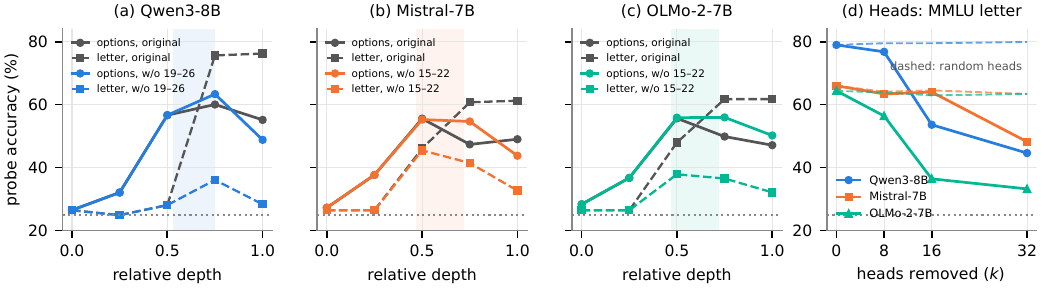}
\caption{(a)--(c) Probe accuracy by depth, original (gray) and without a third-region block (color; shaded: removed layers); solid: option probe; dashed: letter probe. (d) Letter accuracy after zeroing the top-$k$ attributed heads (solid) or $k$ random heads (dashed). Dotted: chance.}
\label{fig:mec}
\end{figure*}

Fig.~\ref{fig:mec}(d) shows the ablation of the heads with the highest attribution to the correct letter, selected on questions 500 to 999 and evaluated on questions 0 to 499. Removing 32 of these heads reduced letter accuracy from 79.0\% to 44.6\% in Qwen3-8B, from 66.0\% to 48.2\% in Mistral-7B, and from 64.4\% to 33.2\% in OLMo-2-7B, and in Qwen3-8B and OLMo-2-7B removing 16 heads already reduced it by 25 and 28 percentage points. In contrast, random heads from the same layers changed letter accuracy by at most 3.4 percentage points, and removing the selected heads changed cloze accuracy by at most 0.8 percentage points. The selection is stable: of the 32 heads chosen on the selection set, 29, 28, and 23 match those chosen on the evaluation questions themselves. These heads lie in the second half of the network, between layers 23 and 35 in Qwen3-8B, 16 and 31 in Mistral-7B, and 17 and 31 in OLMo-2-7B.

\subsection{Linear Probes}
Shuffled-label controls stayed between 22\% and 28\%, and the option probe on the embedding layer reached 26.5\% to 28.3\%, indicating that the identity of the option tokens alone does not explain accuracy in later layers. It does not, however, rule out lexical cues that arise in context, such as surface compatibility between the option and the question. In the original models, the option probe reaches 60.1\%, 55.5\%, and 55.6\% between the middle and three quarters of the network, above the models' own cloze accuracy, while the letter probe only approaches letter-format accuracy at $3L/4$.

Fig.~\ref{fig:mec}(a)--(c) details one third-region block in each model. In Qwen3-8B without layers 19 to 26, the option probe reaches 63.3\% at $3L/4$, against 60.1\% for the original, while the model scores 24.6\% in the letter format; in Mistral-7B and OLMo-2-7B without layers 15 to 22, it reaches 54.6\% and 56.0\%, against 47.3\% and 49.9\%. In contrast, the letter probe drops to 36.0\%, 41.4\%, and 36.5\% at the same depth. That is, information about the correct answer remains linearly accessible from the options, but does not reach the last prompt position. One explanation consistent with the head ablation is that the final heads responsible for the letter now receive a residual stream different from the one seen during training; however, that ablation was performed on the full models, and we did not directly test whether the same heads fail in the pruned models. This agrees with Shi et al.~\cite{shi2026collapse}, who attributed the collapse to a failed decision transition rather than to lost representations, and refines it: the answer remains linearly decodable from the options, and what fails is its expression in the letter format. Note that this evidence is representational: it shows that the information is present, not that the model can use it without adaptation, which we test next.

\subsection{Format Recovery}
Table~\ref{tab:rec} shows the effect of the short multiple-choice fine-tuning. In the unpruned models, it changed neither format (at most 0.9 percentage points), indicating that the fine-tuning by itself does not improve MMLU performance. In the models without the third-region blocks starting at layer 19 (Qwen3-8B) and 15 (the others), letter accuracy rose from near chance to 62.6\%, 55.1\%, and 51.3\%, that is, 81\% to 88\% of the original, with cloze accuracy practically unchanged. For the first-region blocks starting at layers 9 and 11, the gain was small or absent.

Moreover, the option probe at $3L/4$, measured before fine-tuning, predicts its outcome: across the nine pruned configurations, its Spearman correlation with letter accuracy after fine-tuning was $0.80$ ($p=0.01$). Thus, when the information is linearly accessible, a short fine-tuning on external data lets the model use it again. Since these datasets may share content with some MMLU subjects, this shows that the format is recoverable with external data, not that no relevant knowledge was introduced; still, the absence of gains in the unpruned model and in the first-region blocks indicates that, for the third-region blocks, the letter drop mainly reflects a loss of answer format.

\begin{table}[t]
\caption{MMLU accuracy (\%) before and after multiple-choice fine-tuning, and option probe at $3L/4$ before fine-tuning. Pruned models had already been post-trained.}
\label{tab:rec}
\centering
\setlength{\tabcolsep}{3pt}
\footnotesize
\begin{tabular}{llccc}
\toprule
Model & Configuration & Probe & Letter & Cloze \\
\midrule
\multirow{4}{*}{Qwen3-8B} & Original & 60.1 & 76.8$\rightarrow$76.1 & 48.9$\rightarrow$49.8 \\
 & Block 11--18 & 36.4 & 37.5$\rightarrow$43.4 & 41.2$\rightarrow$41.0 \\
 & Block 19--26 & 57.7 & 33.5$\rightarrow$62.6 & 39.4$\rightarrow$41.1 \\
 & Relative norm & 43.5 & 49.0$\rightarrow$55.0 & 40.6$\rightarrow$42.4 \\
\midrule
\multirow{4}{*}{Mistral-7B} & Original & 47.3 & 62.6$\rightarrow$62.4 & 47.1$\rightarrow$47.5 \\
 & Block 9--16 & 35.6 & 22.2$\rightarrow$24.7 & 36.4$\rightarrow$33.4 \\
 & Block 15--22 & 47.0 & 26.8$\rightarrow$55.1 & 33.8$\rightarrow$33.3 \\
 & Relative norm & 45.0 & 54.8$\rightarrow$58.4 & 35.9$\rightarrow$37.4 \\
\midrule
\multirow{4}{*}{OLMo-2-7B} & Original & 49.9 & 62.0$\rightarrow$61.8 & 47.5$\rightarrow$47.4 \\
 & Block 9--16 & 36.6 & 27.0$\rightarrow$37.2 & 38.0$\rightarrow$38.9 \\
 & Block 15--22 & 49.5 & 25.8$\rightarrow$51.3 & 35.2$\rightarrow$35.1 \\
 & Relative norm & 49.3 & 60.7$\rightarrow$60.8 & 38.2$\rightarrow$38.7 \\
\bottomrule
\end{tabular}
\end{table}

\subsection{Ranking of Pruning Criteria (Exploratory Analysis)}
\begin{figure}[t]
\centering
\includegraphics[width=0.75\columnwidth]{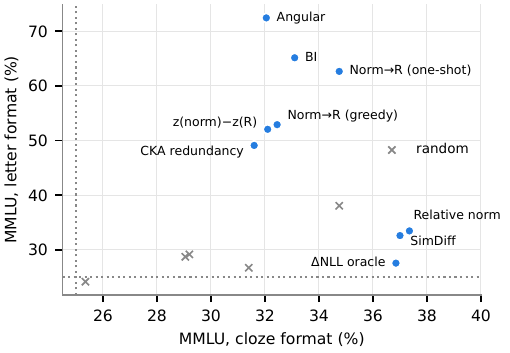}
\caption{Qwen3-8B with eight layers removed by each criterion, without post-training. Gray markers indicate random subsets, and dotted lines indicate chance.}
\label{fig:crit}
\end{figure}

Fig.~\ref{fig:crit} shows the accuracy of each pruning criterion in both formats for Qwen3-8B. Criteria that remove final layers, such as angular distance and BI, perform best in the letter format but poorly in cloze, whereas relative norm, SimDiff, and the $\Delta$NLL oracle show the opposite trend. Although the paired bootstrap confidence interval over questions ($[-0.78, -0.40]$) excludes zero---indicating stability with respect to the question sample---the Spearman correlation across the nine fixed criteria ($\rho = -0.53, p = 0.14$) is not statistically significant, and the inversion did not hold in Mistral-7B ($\rho = 0.75$) or OLMo-2-7B ($\rho = 0.82$). Thus, while criterion rankings can shift with evaluation format, this inversion is not a general property across models.

\section{Conclusions}
In this work, we investigated whether the MMLU drop after layer pruning reflects a loss of answer knowledge or a loss of answer format. The outcome depends on the depth of the removed block. Removing blocks from the first half of the network drives both the letter format and the option probe close to chance, indicating a genuine loss of information. Conversely, removing blocks centered between 53\% and 76\% of the network depth drives letter accuracy to chance while answer information remains linearly accessible and can be recovered with 2,000 external questions. Furthermore, in the unpruned model, the letter format relies on a small subset of attention heads in the final layers whose ablation leaves cloze accuracy intact. Evaluating pruned models solely via the letter format therefore overestimates the information lost in middle-to-deep blocks, and linear probes were a good indicator of when performance is recoverable.

Our findings are subject to limitations that motivate future work: experiments were restricted to three 7B--8B base models, a single block size and post-training recipe, and 500-question ablations on unpruned models ($\text{SE} \approx 2$ percentage points). Additionally, linear probes measure accessibility rather than causal model usage, and external fine-tuning data may partially overlap with MMLU subjects. Future studies should extend this analysis to larger and instruction-tuned models, generative benchmarks, and pruning criteria designed to preserve format-critical attention heads.

\section*{Acknowledgments}
\ifanonimo\else
This study was financed in part by the Coordenação de Aperfeiçoamento de Pessoal de Nível Superior, Brazil (CAPES), Finance Code 001. The authors thank the Fundação de Amparo à Pesquisa do Estado do Rio Grande do Sul (FAPERGS), Brazil, for financial support under Award Agreement 22/2551-0000598-5.
\fi
Parts of the writing and analysis of this work were assisted by Claude~\cite{anthropic2026claude}, and all content was reviewed by the authors.

\bibliographystyle{IEEEtran}
\bibliography{refs}

\end{document}